\documentclass{article} 
\usepackage{iclr2027_conference,times}

\usepackage{amsmath,amsfonts,bm}

\def\eqref#1{equation~\ref{#1}}

\def\1{\bm{1}}

\def\eps{{\epsilon}}

\def\vc{{\bm{c}}}

\def\vr{{\bm{r}}}

\DeclareMathAlphabet{\mathsfit}{\encodingdefault}{\sfdefault}{m}{sl}
\SetMathAlphabet{\mathsfit}{bold}{\encodingdefault}{\sfdefault}{bx}{n}
\newcommand{\tens}[1]{\bm{\mathsfit{#1}}}

\def\tD{{\tens{D}}}
\def\td{{\tens{d}}}
\def\tE{{\tens{E}}}

\def\tG{{\tens{G}}}

\def\tM{{\tens{M}}}

\def\tS{{\tens{S}}}

\def\tU{{\tens{U}}}
\def\tV{{\tens{V}}}

\def\tZ{{\tens{Z}}}
\def\tTheta{{\bm{\Theta}}}

\def\gL{{\mathcal{L}}}

\def\gU{{\mathcal{U}}}

\def\gY{{\mathcal{Y}}}

\def\sR{{\mathbb{R}}}

\providecommand{\speedup}[1]{#1\times}
\providecommand{\readamscore}[2]{\ensuremath{#1_{\pm #2}}}
\providecommand{\readambest}[2]{\ensuremath{\mathbf{#1}_{\pm #2}}}
\providecommand{\readammem}[2]{\small{\ensuremath{#1}} \footnotesize{#2}}
\providecommand{\readammemsaved}[3]{\small{\ensuremath{#1}} \footnotesize{#2}~(#3\%)}
\providecommand{\readamfactor}[3]{
  \small{\ensuremath{\mathbf{#1}}} \footnotesize{#2}\ensuremath{_{\speedup{#3}}}}

\usepackage{hyperref}
\usepackage{url}
\usepackage{xspace}
\usepackage[inline]{enumitem}
\usepackage{cleveref}
\usepackage{amssymb}
\usepackage{todonotes}

\usepackage{booktabs}       
\usepackage{amsfonts}       
\usepackage{nicefrac}       
\usepackage{microtype}      
\usepackage{xcolor}         

\usepackage{amsmath}
\usepackage{mathtools}
\usepackage{amsthm}
\usepackage{graphicx}
\usepackage[table,dvipsnames]{xcolor}
\usepackage[many]{tcolorbox}
\usepackage{xspace}
\usepackage{tabularx}
\usepackage{multirow}
\usepackage{ctable,booktabs}
\usepackage{makecell}
\usepackage{subcaption}
\usepackage{wrapfig}
\usepackage{algorithm}
\usepackage{algpseudocode}
\usepackage{amsmath}
\usepackage{setspace}
\usepackage[subtle]{savetrees} 

\newcolumntype{P}[1]{>{\centering\arraybackslash}p{#1}}
 
\newcommand{\graytext}[1]{\textcolor{black!60}{#1}}
\newcommand{\bluecell}[0]{\cellcolor{blue!20}}
\newcommand{\graycell}[0]{\cellcolor{gray!10}}
\newcommand{\yellowcell}[0]{\cellcolor{yellow!12}}

\newcommand{\sysname}{\textsc{ReAdam}\xspace}

\newcommand{\highlight}[1]{ \textcolor{blue}{#1}}
\newcommand{\commentc}[1]{ \textcolor{gray}{#1}}

\newcommand{\changed}[1]{#1}

\newcommand{\bunderbrace}[2]{%
  \begin{array}[t]{@{}c@{}}
  \underbrace{#1}\\
  \highlight{#2}
  \end{array}
}

\newif\ifverbose
\verbosetrue 

\newif\ifverbose
\verbosetrue 

\title{\sysname: \textbf{Re}formulating \textbf{Adam} for Low-bit Quantization}

\iclrfinalcopy

\author{Darshan Prabhu~$^{\dagger}$, Dan Jurafsky~$^{\ddagger}$ \& Preethi Jyothi~$^{\dagger}$ \\
$^{\dagger}$~Indian Institute of Technology Bombay\\
$^{\ddagger}$~Stanford University\\
\texttt{\{darshanp,pjyothi\}@cse.iitb.ac.in} \\
\texttt{jurafsky@stanford.edu}
}

\begin{document}

\maketitle

\begin{abstract}
Adaptive optimizers like Adam are very effective for model training, adaptively adjusting the learning rate for each learnable parameter using first- and second-order gradient statistics. However, storing these moments substantially increases the memory footprint. Existing memory-efficient optimizers aim at preserving Adam's optimizer state representation and quantizing the first- and second-order moments independently. However, these raw moments are unbounded and prone to outliers, thus requiring more elaborate and memory-intensive quantization schemes. We pose a different question: \emph{instead of improving how Adam's existing optimizer state can be quantized, can the optimizer state itself be reparameterized to be more amenable to quantization?} To this end, we derive a new scale-normalized reformulation of Adam in \sysname by separating the optimizer state into
\begin{enumerate*}[label=(\roman*)]
    \item a gradient scale and
    \item a normalized quantity corresponding directly to Adam's effective update.
\end{enumerate*}
%
We establish that the square root of the second moment is a particularly effective choice for the scale. 
\sysname is an equivalent reformulation of Adam using these two new optimizer coordinates, that are much more compression-friendly compared to the raw moments of Adam.
%
\sysname performs on par with existing low-bit optimizers across multiple benchmarks and modalities (text, speech, and vision), while also reducing optimizer-state memory usage by $5.3\%$~(relative). 
\changed{Code for~\sysname is available here: \url{https://github.com/Darshan7575/bitsandbytes}}.  

\end{abstract}
\section{Introduction}

Adam~\citep{adam,adamw} is arguably the most popular adaptive optimizer in modern machine learning. Adam maintains moving averages of gradients and squared gradients (i.e., first- and second-order moments) for every learnable parameter, which are subsequently used to make per-parameter adjustments. However, storing these two moment tensors as the optimizer state incurs substantial memory costs, thus limiting the batch sizes that can be used to train models. This makes optimizer state compression an important problem to tackle for memory-efficient learning.

A natural approach towards reducing optimizer memory is to compress the raw moment tensors. The most well-known prior work in this direction uses blockwise quantization to design 8-bit optimizers that perform at par with unquantized 32-bit optimizers~\citep{8bitadam}. More recent work~\citep{4bitadam} has further reduced optimizer state precision to 4 bits through careful outlier handling and partitioning of the moment tensors into blocks.

Quantizing Adam's first- and second-order moments directly is challenging given the nature of the moments. Their absolute magnitudes depend on the gradient scales, which can vary widely across parameters. The quantizer must therefore account for outliers through scaling factors, fine-grained moment partitioning or other auxiliary information, which adds to memory and computation costs. This additional overhead raises the question of whether the raw moments need to be reconstructed accurately at all. Adam's parameter update involves the first moment normalized by the square root of the second moment. Hence, an accurate reconstruction of the raw moments themselves may not be necessary as long as the effective update can be reconstructed.

This motivates reconsidering the representation of Adam's optimizer state itself. Instead of storing two scale-dependent moment tensors, can we reformulate the optimizer state to store a gradient scale separately from Adam's effective update? To this end, we introduce \sysname, a scale-normalized reformulation of Adam well suited to quantization. \sysname redefines Adam's optimizer state in terms of (i) a coordinate-wise gradient scale and (ii) Adam's effective update. We choose the scale to be the square root of the bias-corrected second-order moment. This quantity appears in Adam's original formulation as a denominator term normalizing the first-order moment. For this equivalent reformulation of Adam, we derive recursive expressions for both the scale and the effective update as functions of the incoming gradient relative to the previous scale ($\S$~\ref{subsec:readam_formulation}).

The two new optimizer state coordinates in \sysname -- the gradient scale and Adam's effective update -- exhibit desirable compression properties. By design, the scale retains gradient-magnitude information but it can be compressed effectively using existing quantization approaches such as Adafactor~\citep{adafactor} ($\S$~\ref{subsec:scale_compression}). For standard values of the first- and second-moment decay rates, Adam's effective update admits bounds independent of the gradient magnitude and remains within a range suitable for low-bit quantization~\citep{adam} ($\S$~\ref{subsec:quantize_update}). Beyond compression, we also show how scale normalization clarifies the role of Adam's historical gradients on its effective update ($\S$~\ref{subsec:moment_reformulation}).

We empirically demonstrate that the new optimizer state coordinates of \sysname can be represented using 4 bits with further memory cost reductions (compared to prior work on 4-bit compression~\cite{4bitadam}). \sysname matches baseline Adam performance on a diverse set of tasks and multiple modalities (text, speech and vision), while being substantially more memory-efficient ($\S$~\ref{sec:expts}).

\section{Related Work}

\paragraph{Memory-efficient optimizers.} A long line of prior work targets Adam's memory costs by storing a reduced set of statistics. Techniques like Adafactor~\citep{adafactor}, SM3~\citep{anil2019memory}, extreme tensoring~\citep{chen2020extreme}, CAME~\citep{luo2023came} and Adam-mini~\citep{zhang2025adam} explore memory reductions through sharing or factorizing second-moment estimates. Existing techniques such as SMMF~\citep{park2025smmf} and AdaLomo~\citep{lv2024adalomo} extend factorization to both moments and couple factorized statistics with memory-efficient parameter updates, respectively. Rather than focusing on moment sharing or factorization, other prior work aims to explicitly compress gradient history via low-rank projections~\citep{pmlr-v235-zhao24s,pmlr-v267-nguyen25f} or compression schemes with error feedback~\citep{modoranu2024microadam}. A common motivation behind these techniques is identifying what information to retain from gradient histories for effective optimization. Other compression techniques reduce storage costs through pruning~\citep{frantar2022gptq,yao2022zeroquant,dettmers2022gpt3} and quantized low-rank adaptation~\citep{dettmers2023qlora,xu2024qa}. There are also systems-driven compression approaches that \changed{reduce redundancy and storage costs~\citep{rajbhandari2020zero,chen2016training} or communication costs~\citep{tang20211} incurred in distributed training}. \sysname adopts a different line of attack, namely reformulating Adam's optimizer states so as to obviate the need for complex moment sharing or factorization schemes.

\paragraph{Quantization of optimizer states.} The line of work most closely related to \sysname explores the quantization of optimizer states. A key challenge here is to accurately represent gradient statistics, despite their outliers and varying ranges, using only a few bits. \cite{8bitadam} uses block-wise quantization to design an 8-bit optimizer, while \cite{4bitadam} pushes it down to 4 bits by carefully handling outliers and small second moments. SOLO~\cite{xu2025pushing} targets even lower precision of 2--3 bits using logarithmic quantization and momentum hyperparameters. Combinations of quantization and factorization have also been explored~\cite{han2025q}. Quantization could affect convergence and optimizer dynamics, which have been theoretically characterized in recent work~\cite{tang2026convergence,topollai2026understanding}. Unlike these prior works, \sysname rethinks which quantities to store rather than how to quantize raw moments and introduces a new basis for low-bit quantization.

\paragraph{Revisiting Adam's updates.} A rich body of work (including AdamW~\citep{adamw}, Adan~\citep{adan}, AMSGrad~\citep{j.2018on}, AdaBelief~\citep{zhuang2020adabelief}, etc.) aims to revise Adam's update rule to improve training stability and generalization. More recent work, especially for LLM training, proposes substantial changes to the optimizer through matrix preconditioning or orthogonalized momentum (e.g., Shampoo~\citep{gupta2018shampoo}, Muon~\citep{jordan2024muon}, etc.). Simplified sign-based optimization techniques such as SignSGD~\citep{bernstein2018signsgd} and Lion~\citep{chen2023symbolic} are also popular. \cite{dissecting_adam} examines Adam's optimizer design space by disentangling gradient signs from their relative variance. \sysname, in contrast, preserves Adam's original update rule while expressing its optimizer states using new coordinates.



\section{Our Method:~\sysname}

\subsection{A quick overview of Adam}\label{subsec:adam}
Adam~\citep{adam} uses historical gradient estimates, namely exponentially weighted moving averages~(EMAs) of past gradients and their element-wise squares, to adaptively determine parameter updates. Consider a parameter matrix $\tTheta \in \sR^{n \times m}$ optimized with respect to a loss function $\gL$ over $T$ optimization steps. At any step $t \in \{1, 2, \ldots, T \}$, let $\tTheta_{t}$ denote the current parameters and $\tG_t = \nabla_{\tTheta_{t}} \mathcal{L}$  denote the instantaneous mini-batch gradient. Adam maintains the EMAs of the gradient $\tG_t$ and its element-wise square $\tG_t^{ 2}$:
\begin{equation}
    \tM_t = \beta_1 \tM_{t-1} + (1-\beta_1) \tG_t \quad\quad\quad \tV_t = \beta_2 \tV_{t-1} + (1-\beta_2) \tG_t^{ 2} \label{eq:adam_moments}
\end{equation}
where $\beta_1, \beta_2 \in [0, 1)$ control the decay rates of the respective averages. 
Since both moment estimates are initialized to zero, Adam applies a bias correction to offset this effect as follows:
\begin{equation}
    \hat \tM_t = \tM_t / (1 - \beta_1^t) \quad\quad\quad \hat \tV_t = \tV_t / (1-\beta_2^t) \label{eq:adam_moments_bias_corrected}
\end{equation}
Finally, $\tTheta_{t+1}$ is computed as:
\begin{equation}
    {\tTheta}_{t+1} = {\tTheta}_{t} -  \eta_t \tU_t \quad\quad \text{where } \;\; \tU_t = \frac{\hat \tM_t}{\sqrt{\hat \tV_t} + \epsilon} \label{eq:adam_update}
\end{equation}
where $\eta_t$ is the learning rate at step $t$ and $\epsilon > 0$ is a small constant added for numerical stability. We refer to $\tU_t$ as the \emph{effective update} induced by Adam in the parameter space at step $t$. \changed{For $\beta_1^2 < \beta_2$, using Cauchy’s inequality, it turns out that $\tU_t$ is coordinate-wise upper-bounded by a constant that is solely a function of the decay rates~(see Appendices 3 and 4 in~\cite{miahi2026understanding})}. This guarantees a fixed numerical range, which is further established empirically in~\Cref{subsec:quantize_update}.  



\subsection{\underline{\textbf{Re}}formulating \underline{\textbf{Adam}} for Quantization~(\sysname)}\label{subsec:readam_formulation}

An important observation from~\Cref{subsec:adam} is the mismatch between numerical ranges of Adam's raw moments~($\tM_t, \tV_t$) and its effective parameter update~($\tU_t$). The raw moments (and their bias-corrected counterparts) are unbounded, exhibit wide ranges and are prone to outliers~\citep{8bitadam,4bitadam}, whereas $\tU_t$ is theoretically bounded and more well-behaved.
This disparity arises because $\tU_t$ is computed as the coordinate-wise ratio of $\hat \tM_t$ to $\sqrt{\hat \tV_t}$~(ignoring $\epsilon$). Both $\hat \tM_t$ and $\sqrt{\hat \tV_t}$ scale by the same factor under a positive rescaling of the gradient history, which cancels out in their ratio. This makes the resulting normalized update $\tU_t$ invariant to the absolute gradient scale~\citep{adam,dissecting_adam}. We refer to this as Adam's inherent \emph{scale normalization}.
Standard Adam maintains this normalization via the effective update in~\cref{eq:adam_update}. In \sysname, we make this explicit in the optimizer state's representation: a scale transforms incoming quantities into normalized counterparts that are subsequently used to calculate $\tU_t$. By maintaining the scale separately from the effective update in this manner, we isolate the absolute gradient magnitudes from the update recurrence, thus yielding a new optimizer state that is more amenable to low-bit quantization.

We begin by defining the scale. In Adam's effective update $\tU_t = \hat \tM_t / \sqrt{\hat \tV_t}$ (ignoring $\epsilon$), ${\sqrt{\hat \tV_t}}$ is already used to normalize momentum. Thus, we choose the scale $\tS_{t-1}$ to be $\sqrt{\hat \tV_{t-1}}$ to align well with Adam's effective update. We can now define an equivalent reformulation of Adam in terms of the new optimizer state coordinates $\tU_t$ and $\tS_t$, instead of $\hat \tM_t$ and $\hat \tV_t$, through the following recurrence relations:
\begin{equation}
\begin{gathered}
    \begin{aligned}
        \tU_t &= \frac{(1 - a_t) \tU_{t-1} + a_t \tZ_{t}}{\sqrt{(1 - b_t) + b_t \tZ_t^{ 2} } + \epsilon} \quad\quad
        \tS_t = \tS_{t-1} \odot \sqrt{(1 - b_t) + b_t \tZ_t^{ 2}}
    \end{aligned} \\[1.5ex]
    \text{where } \quad\;\; \tZ_t = \frac{\tG_{t}}{\tS_{t-1} + \epsilon} , \;\; a_t = \frac{(1 - \beta_1)}{(1 - \beta_1^t)} \text{and } \;\; b_t = \frac{(1- \beta_2)}{(1 - \beta_2^t)}
\end{gathered}
\label{eq:readam_recursive_updates}
\end{equation}
Substituting $\hat \tM_t = \tS_t \odot \tU_t$ and $\hat \tV_t = \tS_t^2$ in the original moment recurrences results in recurrences in these new coordinates. The complete derivation is provided in~\Cref{app:scale_derivation}. For the initial step~($t=1$), we set $\tS_1 = \mid\tG_1\mid$ and $ \tU_1 = \texttt{sign}(\tG_1)$, consistent with Adam's first-step calculations. During training, since~$\tS_t$ is computed through a multiplicative recurrence, if an entry of $\tS_{t-1}$ becomes zero, then it remains zero indefinitely. Fortunately, for such cases, we can simply bypass the recurrence and directly update the scale using $\tS_t = \sqrt{b_t} \cdot \mid \tG_t \mid$. This follows because $\tS_{t-1} = 0$ implies $\hat \tV_{t-1} = 0$, causing the recursive formulation of the second moment to reduce to $\hat \tV_{t} = b_t \cdot \tG_t^2$.

Intuitively,~\Cref{eq:readam_recursive_updates} can be interpreted as operating within a scale-normalized coordinate system, with $\tS$ serving as the reference unit. The incoming raw gradient $\tG_t$ is normalized by $\tS_{t-1}$ to operate within these coordinates, where $\tU_t$ evolves according to its own update dynamics. Adam's history can also be analyzed through this scale-normalized lens, which we explore in~\Cref{subsec:moment_reformulation}.
\begin{wrapfigure}{r}{0.505\textwidth}
\vspace{-20pt}
\begin{minipage}{0.505\textwidth}

\begin{algorithm}[H]
\caption{\sysname\ for a matrix parameter $\tTheta$ with factored scale and quantized update}
\label{alg:readam}
\setstretch{1.1}

\begin{algorithmic}[1] 
\State \textbf{Inputs:} Initial parameters $\tTheta_0 \in \sR^{n \times m}$, step sizes $\{\eta_t\}_{t=1}^T$, decay rates $\beta_1,\beta_2$, quantization function $\texttt{Q}$, constant $\epsilon$

\State Initialize $\tU_0 = 0$, $\vr_0 = 0$, $\vc_0 = 0$
\For{$t = 1$ \textbf{to} $T$}
    \State $\tG_t \gets \nabla_{\tTheta_{t}} \mathcal{L}$
    \If{$t = 1$}
        \State $\tU_1 \gets \texttt{sign}(\tG_1)$
    \Else
        \State $\hat{\vr}_{t-1} \gets \vr_{t-1} / (1-\beta_2^{t-1})$
        \State $\hat{\vc}_{t-1} \gets \vc_{t-1} / (1-\beta_2^{t-1})$
        \State $\tilde{\tS}_{t-1} \gets \sqrt{\dfrac{\left(\hat{\vr}_{t-1} \hat{\vc}_{t-1}^T \right)}{\left(\1_n^T \hat{\vr}_{t-1}\right)}}$
        \State $\tZ_t \gets \tG_t / (\tilde{\tS}_{t-1} + \epsilon)$
        \State $a_t \gets (1 - \beta_1) / (1-\beta_1^{t})$
        \State $b_t \gets (1 - \beta_2) / (1-\beta_2^{t})$
        \State $\tU_t \gets \dfrac{(1 - a_t) \cdot \tU_{t-1} + a_t \cdot \tZ_t}{\sqrt{(1-b_t)+ b_t \cdot \tZ_t^{2}}+\epsilon}$
    \EndIf
    \State $\vr_t \gets \beta_2 \vr_{t-1} + (1-\beta_2) (\tG_t^{ 2}) \1_m$
    \State $\vc_t \gets \beta_2 \vc_{t-1} + (1-\beta_2) \1_n^T (\tG_t^{ 2})$
    \State $\tTheta_t \gets \tTheta_{t-1}-\eta_t \tU_t$
    \State $\tU_t \gets \texttt{Q}(\tU_t)$ \Comment{quantize to $b$ bits}
\EndFor
\end{algorithmic}

\end{algorithm}

\end{minipage}
\vspace{-42pt}
\end{wrapfigure}
More importantly, ignoring $\epsilon$\footnote{The role of $\epsilon$ in both Adam and~\sysname is to prevent division-by-zero errors. Following prior literature~\citep{dissecting_adam}, we omit $\epsilon$ from theoretical derivations and reintroduce it in actual implementations.},~\Cref{eq:readam_recursive_updates} is an exact reparameterization of Adam: it produces the same parameter updates while maintaining optimizer states $\tU_t$ and $\tS_t$ instead of $\tM_t$ and $\tV_t$. These new states are particularly attractive for quantization because $\tS_t$ is directly derived from the second moment $\tV_t$, for which several well-established compression techniques exist, while $\tU_t$ is well-bounded~\citep{adam} thus permitting a simple quantization scheme. Our complete optimizer with quantization~\sysname is presented in~\cref{alg:readam}; details of the quantization mechanisms are presented next.


\subsubsection{Compressing the scale~\texorpdfstring{$\tS_{t-1}$}{(S\_t-1)}}\label{subsec:scale_compression}
Since the scale $\tS_{t-1}$ is directly related to the second moment~($\tS_{t-1} = \sqrt{\hat{\tV}_{t-1}}$), compression techniques like Adafactor~\citep{adafactor}, originally designed for $\tV_t$, can naturally be extended to compress $\tS_{t-1}$. The core idea of Adafactor is to maintain a low-rank, specifically rank-1, approximation of the full second moment $\tV_t$. \cite{adafactor} analytically show that this optimal rank-1 reconstruction is uniquely determined by its row and column sums~(see Lemma 1 of \cite{adafactor} for details). Since these sums propagate linearly through the EMA equation, approximating the full second-moment EMA simplifies to maintaining two separate EMAs over the row and column sums of the squared gradients:
\begin{equation}
    \vr_t = \beta_2 \vr_{t-1} + (1-\beta_2) (\tG_t^{ 2}) \1_m \quad\quad\quad \vc_t = \beta_2 \vc_{t-1} + (1-\beta_2) \1_n^T (\tG_t^{ 2}) \label{eq:adafactor_moment}
\end{equation}
where $\1_\ell = (1, \ldots, 1)^T \in \sR^\ell$ denotes a column vector of $\ell$ ones. During the update calculation, these statistics are bias-corrected, $\hat \vr_t = \vr_t / (1 - \beta_2^t)$ and $\hat \vc_t = \vc_t / (1 - \beta_2^t)$, and then used to reconstruct $\tV_t$: $\tilde{\tV}_t = (\hat{\vr_t} \hat{\vc_t}^T) / (\1_n^T \hat{\vr_t})$. 
However, because the recurrence for $\tS_t$ involves an element-wise square root, the row and column sums cannot propagate through it. As a result, Adafactor's mechanism is not directly applicable to compressing $\tS_t$. But since we know $\tS_t^2 = \hat \tV_t$, we can instead compress $\tS_t^2$, for which the factorization holds. The exact calculations are given in lines $8$-$10$ and $16$-$17$ of~\Cref{alg:readam}. By compressing the scale this way, we reduce its memory footprint from $n \cdot m$ floating-point values down to $n + m$. \changed{In general, for any $N$-D weight tensor, with $N > 1$, we employ Adafactor along its last two axes and compress the scale. For 1D weight vectors, where Adafactor is not defined, we directly quantize $\tS_t$ using the 8-bit Dynamic Tree Quantization~(DTQ) from~\cite{8bitadam}.}

Since~\sysname relies on $\tS_{t-1}$ for normalization at step $t$, we reconstruct $\tS_{t-1}$ at the beginning of the iteration~(line $10$ of~\Cref{alg:readam}) using the existing EMAs~($\vr_{t-1}$ and $\vc_{t-1}$). Once $\tG_t$ is normalized, the scale is no longer needed, and the row and column EMA updates can be scheduled independently of the parameter update; we do it towards the end of the iteration~(lines $16$-$17$). In contrast, Adafactor requires the EMA updates prior to normalization.

\begin{figure}[htbp]
  \centering
    \includegraphics[width=\textwidth]{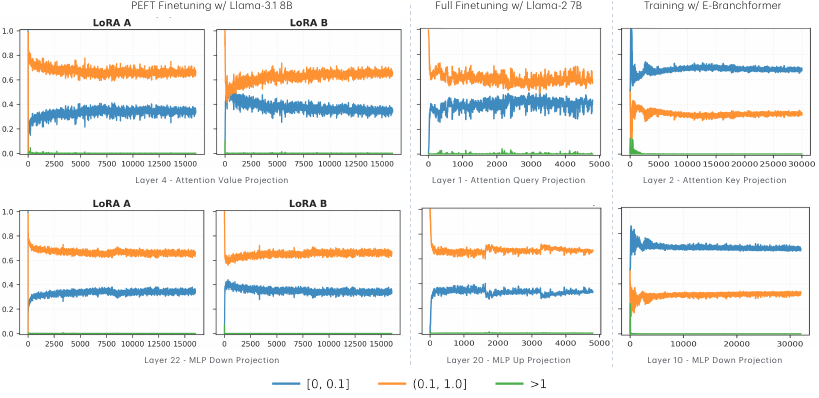}
  \caption{Plots illustrating the distribution of $|U_t|$ over training iterations, across three buckets:~$[0, 0.1]$~(\textcolor{blue}{--}), $(0.1, 1]$~(\textcolor{orange}{--}) and $>1$~(\textcolor{green}{--}). The $x$-axis indicates training steps, and the $y$-axis shows the fraction of parameters falling within that bucket. These plots span three distinct training setups, capturing the behaviour of $\tU_t$ across different layers and diverse architectural blocks.}
  \label{fig:ratio_distribution_u}
\end{figure}

\subsubsection{Quantizing the effective update~\texorpdfstring{$\tU_t$}{(U\_t)}}\label{subsec:quantize_update}

\cite{adam} claim that $\tU_t$'s values are commonly within the interval $[-1, 1]$. Empirically, we also observe that only a very small fraction of parameters satisfy $\mid \tU_t \mid > 1$~(see bucket analysis in~\Cref{fig:ratio_distribution_u}). We leverage this observation and design our quantization scheme with representation levels spanning only the range $[-1,1]$. Although this clips per-coordinate updates to $[-\eta_t,\eta_t]$, we empirically find that such a clamping does not adversely affect training. 
With $[-1,1]$ as our target range and given a budget of $b$ bits for each coordinate of $\tTheta$, we use the following simple quantization scheme. We reserve one bit for the sign, while the remaining $b-1$ bits provide $2^{b-1}$ possible magnitude levels, which are distributed across $[0, 1]$ as follows: half of the levels are spaced uniformly in log-space between $\epsilon$ and $0.1$, while the remaining levels are distributed linearly between $0.1$ and $1$, excluding $0.1$. This simple scheme combines the finer resolution needed for the small fractional values with uniform linear resolution for larger magnitudes. Formally, for $b$ bits with $N = 2^{b - 2}$, we use the following magnitude levels:
\begin{align}
    \gY^{+}
    = \left\{
        \epsilon \left(\frac{0.1}{\epsilon}\right)^{\frac{k}{N-1}}
        :\; k = 0,\ldots,N-1
    \right\} \; \cup \;
    \left\{
        0.1 + \frac{0.9m}{N}
        :\; m = 1,\ldots,N
    \right\}
\end{align}
\changed{These non-negative levels are mirrored to include both signs and sorted to form the full quantization map: $\gY = [ y_0, y_1, y_2, \ldots, y_{4N} ] = \texttt{Sort}(\{ -y \mid y \in \gY^+ \} \cup \gY^+)$.}

\changed{There is one failure case that arises as a consequence of quantizing $\tU_t$ to extremely low bit-widths~(for example, 4 bits). Under low-bit quantization, adjacent levels are separated by relatively large gaps, and small updates in $\tU_t$ are not sufficient to shift the quantized representation to the next level, causing update stagnation. This leads to undesirable weight updates and can destabilize training. To mitigate this, we use stochastic rounding, that probabilistically selects between two nearest quantization levels in proportion to their distance to the actual value. Specifically, let $u \in \tU_t$ be bounded by the quantization levels $y_l$ and $y_h$, i.e., $y_l \le u \le y_h$; we ensure $u$ is clamped within the range $\left[y_0, y_{4N} \right]$ before identifying $l$ and $h$, with $l=h$ at the endpoints. Then, by sampling $\xi \sim \gU[0, 1]$ uniformly from $[0, 1)$, we choose the quantization level as:
\begin{equation}
\begin{aligned}
\texttt{Q}(u) =
\begin{cases}
    h & \text{if } (u - y_l) > \xi \cdot (y_h - y_l)   \\
    l  & \text{otherwise} \\
\end{cases}
\end{aligned}
\label{eq:quant_function}
\end{equation}
Similar techniques have proven effective in prior works~\citep{8bitadam, xu2025pushing}, and for \sysname too, we find that this mechanism prevents update stagnation and substantially stabilizes training.}

%
%

\subsection{A drift-based perspective of scale-normalized Adam}\label{subsec:moment_reformulation}

In this section, we reinterpret the history encoded in Adam's scale-normalized state using new quantities that we call \emph{drifts}. This interpretation is not relevant to quantization, but it highlights two distinct effects of Adam's history: correction of its effective update and adaptation of its reference scale. We first unroll the recursive forms in \Cref{eq:adam_moments} and rewrite Adam's bias-corrected moments as:
\begin{align}
  \hat\tM_t = \tG_t - \tD^m_t \quad\quad 
  \hat\tV_t = \tG_t^2 - \tD^v_t \quad\quad 
  \tU_t = \frac{\tG_t-\tD^m_t}{\sqrt{\tG_t^2-\tD^v_t}+\epsilon}, \label{eq:update_drift}
\end{align}
where the \emph{gradient drift} $\tD^m_t$ and \emph{squared-gradient drift} $\tD^v_t$ are:
\begin{equation}
  \begin{aligned}
    \tD^m_t &= \sum_{k=1}^{t-1}\omega_{k,t}(\beta_1) \left(\tG_{t-k+1}-\tG_{t-k}\right)\\
    \tD^v_t &= \sum_{k=1}^{t-1}\omega_{k,t}(\beta_2) \left(\tG_{t-k+1}^2-\tG_{t-k}^2\right)
  \end{aligned}
  \label{eq:drift_definitions}
\end{equation}
with $\omega_{k,t}(x) = \frac{(x^k - x^{t})}{(1 - x^t)}$ acting as a temporal weighting coefficient.%
\footnote{Since $\beta_1, \beta_2 \in [0, 1)$, for any fixed $t$ and $k \in \{1, \ldots t-1 \}$, $\omega_{k,t}(\beta_1)$ and $\omega_{k,t}(\beta_2)$ are non-negative and non-increasing with lag $k$.}
Detailed derivations for the expressions in \Cref{eq:update_drift} and~\Cref{eq:drift_definitions} are in ~\Cref{app:adam_reinterpretation}.
From this reformulation, we observe that Adam's historical corrections to instantaneous gradient statistics are weighted sums of their first-order temporal differences. This decomposition reveals an implicit lag in Adam's moment estimates introduced by temporal averaging, thereby providing additional intuition for predictive or look-ahead optimization methods such as Adan~\citep{adan}.

Using the scale $\tS_t$, let us define normalized first- and second-moment drifts $\td^m_t$ and $\td^v_t$:
\begin{equation}
  \td^m_t = \frac{\tD^m_t}{\tS_t} \quad\quad\quad \td^v_t = \frac{\tD^v_t}{\tS_t^2} \label{eq:normalized_drifts}
\end{equation}

\paragraph{Normalized first-moment drift.}
Using the definitions of $\hat \tM_t$ and $\tU_t$ from \ref{eq:update_drift} and ignoring $\epsilon$, the normalized first-moment drift $\td^m_t$ in terms of the scale $\tS_t$ and update $\tU_t$ becomes:
\begin{equation}
  \td^m_t=
  \frac{\tG_t}{\tS_t}
  -
  \tU_t
\label{eq:normalized_first_drift}
\end{equation}
Since $\tU_t = \hat \tM_t / \tS_t$, this normalized drift $\td^m_t$ measures how strongly first-moment averaging modifies the current gradient after rescaling, thus making corrections comparable across coordinates with different gradient magnitudes.

\paragraph{Normalized second-moment drift.}
Rearranging the bias-corrected second-moment recurrence gives us the following definition of the normalized second-moment drift $\td^v_t$:
\begin{equation}
  \td^v_t=
  \frac{\beta_2-\beta_2^t}{1-\beta_2} \left[ 1-\left(\frac{\tS_{t-1}}{\tS_t}\right)^2 \right]
  \label{eq:normalized_second_drift}
\end{equation}
(The complete derivation is in ~\Cref{app:adam_reinterpretation}.) Thus, $\td^v_t$ measures just the relative change in scale.

Both the normalized drifts are invariant to a positive rescaling of the gradient history and together signify how Adam's history modifies its effective update in a scale-invariant coordinate system.

\begin{table*}[t]
\centering
\caption{Performance and optimizer-state memory overhead comparisons between~\sysname, full-precision AdamW~(fp32)~\citep{adamw}, 8-bit AdamW~\citep{8bitadam}, and various LPMM configurations~\citep{4bitadam} across five datasets spanning speech, text, and image modalities. Models evaluated include~(from left to right): E-Branchformer~(38M), Llama3 with DoRA $r$=$32$~(54M), Llama3 with LoRA~$r$=$256$~(453M), Llama2-7B~(7B), and BLIP~(224M). All numbers reported are averages across three random seeds. For each task,~\colorbox{yellow!20}{$\phantom{x}$} indicates the top-performing method, and subscripts denote uncertainties. Similarly,~\colorbox{blue!20}{$\phantom{x}$} highlights the method with the maximum memory savings, and subscripts indicate percentage savings relative to the most efficient baseline~(4-bit LPMM with Adafactor). For Commonsense Reasoning, the reported values are the averages across Arc-C, OBQA, and SIQA test splits and the detailed numbers are available in~\Cref{table:commonsense}.  DTQ and AF stand for Dynamic Tree Quantization and Adafactor, respectively.}
\label{table:res_main}
\begingroup
\setlength{\tabcolsep}{1.42pt} 
\renewcommand{\arraystretch}{1.2}
\begin{tabular*}{\linewidth}{l|c|ccc|c}
\hline
\hline
\multicolumn{1}{c|}{\textbf{\small{Method}}}
& \textbf{\small{Librispeech-100h}}
& \makecell{\textbf{\small{Commonsense}}\\\textbf{\small{Reasoning}}}
& \makecell{\textbf{\small{Metamath}}\\\textbf{\small{+ GSM8k}}}
& \makecell{\textbf{\small{Alpaca}}\\\textbf{\small{+ MMLU}}}
& \textbf{\small{MS-COCO}} \\
\hline
\multicolumn{6}{c}{\graycell \rule[-1.0ex]{0pt}{1ex} \textbf{\small{(a)~Performance}}} \\
\arrayrulecolor{black!50}
    \hline
\arrayrulecolor{black}
& \makecell{\textbf{\footnotesize{Test other~(WER)}~$\downarrow$}} & \textbf{\footnotesize{Average~(Acc.)}~$\uparrow$} & \textbf{\footnotesize{Test~(Acc.)}~$\uparrow$} & \textbf{\footnotesize{Test~(Acc.)}~$\uparrow$} & \textbf{\footnotesize{Test~(CIDEr)}~$\uparrow$}  \\

\arrayrulecolor{black!50}
\cline{1-6}
\arrayrulecolor{black}

\small{AdamW}
& \normalsize{\readamscore{16.2}{0.11}} & \readamscore{83.9}{0.40}
& \readamscore{75.5}{1.34} & \readamscore{38.9}{1.89}
& \readamscore{133.5}{0.4} \\

\small{8-bit AdamW}
& \readamscore{16.4}{0.31} & \readamscore{84.3}{0.14}
& \readamscore{74.5}{0.93} & \readamscore{38.2}{0.95}
& \readamscore{133.4}{0.3} \\

\small{4-bit LPMM~(DTQ)}
& \readamscore{16.4}{0.15} & \readamscore{83.2}{0.54}
& \readamscore{71.7}{0.53} & \readamscore{38.6}{4.30}
& \readamscore{133.2}{0.7} \\

\small{4-bit LPMM~(AF)}
& \readamscore{16.5}{0.12} & \readamscore{83.7}{0.51}
& \readamscore{75.2}{0.93} & \readamscore{38.3}{1.18}
& \readamscore{133.4}{0.5} \\

\small{5-bit LPMM~(DTQ)}
& \yellowcell \readambest{16.2}{0.08} & \readamscore{83.8}{0.60}
& \readamscore{73.8}{0.38} & \readamscore{37.8}{1.37}
& \readamscore{133.5}{0.3} \\

\small{5-bit LPMM~(AF)}
& \readamscore{16.3}{0.02} & \readamscore{84.3}{0.14}
& \readamscore{75.0}{0.71} & \readamscore{38.9}{0.85}
& \yellowcell \readambest{133.6}{0.4} \\

\arrayrulecolor{black!30}
    \hline
\arrayrulecolor{black}

\small{4-bit \sysname~(ours)}
& \readamscore{16.6}{0.05} & \yellowcell \readambest{84.7}{0.19}
& \yellowcell \readambest{76.5}{0.40} & \yellowcell \readambest{39.2}{1.27}
& \readamscore{133.3}{0.1} \\


\hline
\multicolumn{6}{c}{\graycell \rule[-1.0ex]{0pt}{1ex} \textbf{\small{(b)~Optimizer-state memory~$\downarrow$}}} \\
\arrayrulecolor{black!50}
    \hline
\arrayrulecolor{black}

\small{AdamW} & \readammem{293.5}{MB} & \readammem{440.32}{MB} & \readammem{3.38}{GB} & \readammem{50.2}{GB} & \readammem{1.67}{GB} \\

\small{8-bit AdamW} & \readammem{75.88}{MB} & \readammem{112.44}{MB} & \readammem{878.1}{MB} & \readammem{12.7}{GB} & \readammem{435.9}{MB} \\

\small{4-bit LPMM~(DTQ)} & \readammem{40.14}{MB} & \readammem{67.28}{MB} & \readammem{452.6}{MB} & \readammem{6.28}{GB} & \readammem{233.9}{MB} \\

\small{4-bit LPMM~(AF)} & \readammem{24.47}{MB} & \readammem{40.04}{MB} & \readammem{236.6}{MB} & \readammem{3.34}{GB} & \readammem{117.6}{MB} \\

\small{5-bit LPMM~(DTQ)} & \readammem{76.49}{MB} & \readammem{121.75}{MB} & \readammem{884.7}{MB} & \readammem{12.55}{GB} & \readammem{437.4}{MB} \\

\small{5-bit LPMM~(AF)} & \readammem{42.80}{MB} & \readammem{67.28}{MB} & \readammem{452.6}{MB} & \readammem{6.48}{GB} & \readammem{224.4}{MB} \\

\arrayrulecolor{black!30}
    \hline
\arrayrulecolor{black}

\small{4-bit \sysname~(ours)}
& \bluecell \readamfactor{23.35}{MB}{4.5} & \bluecell \readamfactor{38.30}{MB}{4.3}
& \bluecell \readamfactor{222.2}{MB}{6.1} & \bluecell \readamfactor{3.15}{GB}{5.7}
& \bluecell \readamfactor{110.9}{MB}{5.7} \\
\hline
\hline
\end{tabular*}
\endgroup
\end{table*} 

\section{Experiments}
\label{sec:expts}

\noindent \textbf{Experimental Setup.} We conduct experiments across a diverse range of tasks, modalities, model scales, and training paradigms:
\begin{enumerate*}[label=(\roman*)]
    \item from-scratch training of an E-Branchformer model~\citep{ebranhcformer}~(38M trainable params) on the 100-hour LibriSpeech corpus~\citep{librispeech} of English read audiobooks~(speech)
    \item Parameter-Efficient Fine-Tuning~(PEFT) of LLaMA-3-8B~\citep{llama3} using DoRA~\citep{dora}~($r=32$, 54M trainable params) on the Commonsense Reasoning benchmark~\citep{commonsense} for multiple-choice questions~(text)
    \item PEFT of LLaMA-3-8B using LoRA~\citep{lora}~($r=256$, 453M trainable params) on the Metamath dataset~\citep{metamath}, with evaluation on the GSM8k benchmark~\citep{gsm8k} for complex mathematical reasoning questions~(text)
    \item full fine-tuning of Llama-2-7B~\citep{llama2}~(7B trainable params) on the Alpaca dataset~\citep{alpaca}, with evaluation on the MMLU benchmark~\citep{mmlu}~(text)
    \item \changed{from-scratch pre-training of GPT-2 Large~\citep{gpt2}~(770M trainable params) on the OpenWebText dataset~\citep{Gokaslan2019OpenWeb}~(text)}
    \item \changed{from-scratch pre-training of Llama-2~\citep{llama2}~(240M trainable params) and two variants of Llama-3~\citep{llama3}~(490M and 8B trainable params) on the English split of the C4 dataset~\citep{c4}~(text)}
    \item \changed{from-scratch training of ResNet-18~\citep{resnet}~(12M trainable params) and ResNet-101~(44M trainable params) on the ImageNet dataset~\citep{imagenet}~(image)}
    and
    \item multimodal fine-tuning of BLIP~\citep{blip}~(224M trainable paramets) on the MS-COCO image captioning task using the Karpathy splits~\citep{mscoco}~(text + image).
\end{enumerate*}
All experiments are run on NVIDIA RTX A6000~(48GB) and NVIDIA B200~(180GB) GPUs using publicly available codebases and toolkits with their default hyperparameters~\footnote{We ensure that all experiments for a particular setting are conducted on the same GPU and environment.}. All experimental results reported are averages across three different seeds (with standard deviations).


\noindent \textbf{Main Results.}~\Cref{table:res_main} compares the performance and optimizer memory footprint of~\sysname against full-precision AdamW, 8-bit AdamW, and various LPMM configurations across tasks spanning different modalities, model sizes, and training paradigms. 
\footnote{We also experimented with SOLO, but found it to have convergence issues while also not being memory efficient in comparison to~\sysname.}
Because LPMM is our strongest baseline, we experiment with both 4- and 5- bit default configurations of their algorithm, where Dynamic Tree Quantization~(DTQ) is used to compress both moments. Since~\sysname uses Adafactor to compress the scale, we also compare against a hybrid LPMM baseline that uses DTQ for the first moment and Adafactor for the second.
Across all tasks,~\sysname consistently matches the performance of AdamW and other baselines while requiring substantially less memory. Minor performance gains are observed in specific settings. However, we attribute these to training stochasticity and do not consider them to be statistically significant.
While achieving on-par performance,~\sysname requires only $7.2\%$ of the optimizer memory required by full-precision AdamW and $28\%$ of that required by 8-bit Adam. Compared with the most memory-efficient baseline~(4-bit LPMM with Adafactor),~\sysname achieves an additional $5.3\%$ relative reduction in optimizer memory owing to our scale-normalized reformulation, which reduces the need for auxiliary tracking states. 

\begin{figure}[h]
  \centering
    \includegraphics[width=\textwidth]{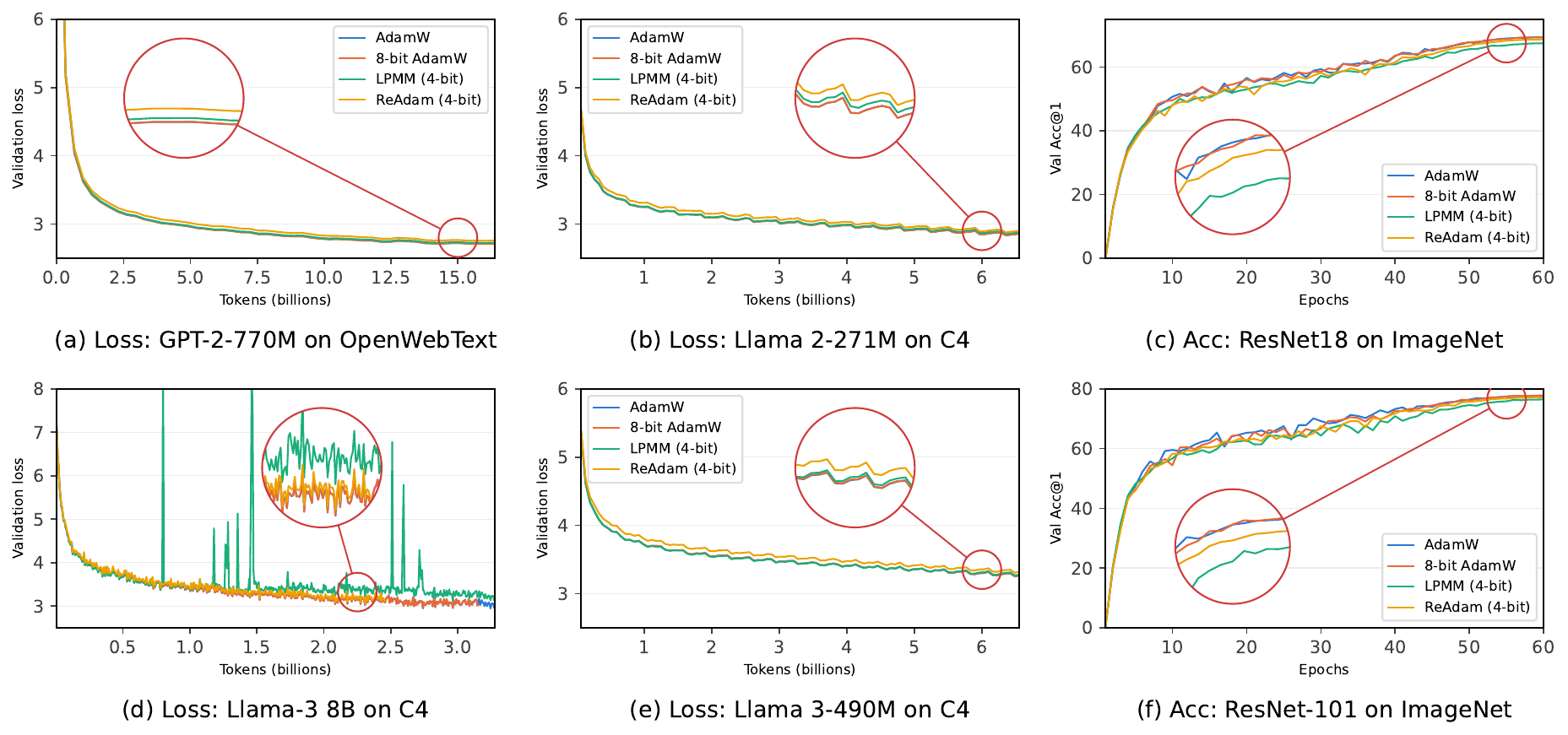}
  \caption{\changed{Validation loss and accuracy curve trends comparing \sysname, full-precision AdamW, and other low-bit optimizers across pretraining runs for GPT-2-774M, Llama2-271M, Llama3-490M, Llama3-8B, ResNet18, and ResNet101.}}
  \label{fig:loss_curves}
\end{figure}

\changed{Additionally, to assess the effectiveness of~\sysname for pretraining, in~\Cref{fig:loss_curves}, we train GPT-2, Llama2, Llama3, and ResNet models from scratch, and report their validation loss and accuracy curves. Across all settings, we find~\sysname to closely track full-precision AdamW and other baselines, while achieving the lowest optimizer memory footprint. A small offset appears between full-precision AdamW and \sysname in early iterations, which fades as training progresses. We hypothesize that this stems from the conservative lag caused by quantizing $\tU_t$ to $[-1,1]$. Finally, to verify that these loss curves translate into comparable downstream performance, in~\Cref{table:lm_eval}, we also report evaluations on a subset of benchmarks from the LM Evaluation Harness framework~\citep{eval-harness}. For GPT-2 Large trained on 15B tokens, full-precision AdamW, 8-bit AdamW, LPMM and~\sysname all perform comparably, with~\sysname requiring the least amount of memory. In the Llama experiments, where the models are trained on 6B tokens, we find full-precision AdamW to achieve the highest score, followed by 8-bit Adam and LPMM, with~\sysname performing comparably to LPMM.}   

\vspace{-2em}

\begin{figure}[t!]
  \centering
  \begin{minipage}[t!]{0.59\textwidth}
    \centering
    \setlength{\tabcolsep}{1.8pt} 
    \captionof{table}{\changed{Wall time, Throughput, FLOPs, and Optimizer State Memory comparison for GPT2-Large, LLama-3 and ResNet18 during one model step~(forward + backward).}}
    \begin{tabular}{ l | c | ccc | c }
        \hline
        \hline
    
        \multicolumn{1}{c|}{\multirow{1}{*}{\textbf{\scriptsize{Model}}}} & \multirow{1}{*}{\textbf{\scriptsize{Optimizer}}} & \multicolumn{1}{c}{\textbf{\scriptsize{\makecell{Time taken \\ for 1 step \\ (in ms)}}}} & \multicolumn{1}{c}{\textbf{\scriptsize{\makecell{Throughput \\ (in  tokens/s \\ or samples/s)}}}} & \multicolumn{1}{c|}{\textbf{\scriptsize{\makecell{FLOPs \\ per step \\ (in GFLOPs)}}}} & \multicolumn{1}{c}{ \textbf{\scriptsize{\makecell{Optimizer \\ State Size \\ (in MB)}}}}  \\
    
        \hline

        \multicolumn{1}{c|}{\multirow{4}{*}{\scriptsize{\makecell{GPT-2 \\ (770M)}}}} & \scriptsize{AdamW}
        & \scriptsize{170.8} & \scriptsize{23,987} & \scriptsize{21.69} & \scriptsize{5905.4}  \\

        & \scriptsize{8-bit AdamW}
        & \scriptsize{203.0} & \scriptsize{20,175} & \scriptsize{24.77} & \scriptsize{1501.8}  \\

        & \scriptsize{4-bit LPMM}
        & \scriptsize{212.0} & \scriptsize{19,319} & \scriptsize{33.55} & \scriptsize{398.3}  \\

        \arrayrulecolor{black!50}
        \cline{2-6}
        \arrayrulecolor{black}

        & \scriptsize{4-bit~\sysname}
        & \scriptsize{197.3} & \scriptsize{20,755} & \scriptsize{32.91} & \scriptsize{375.3}  \\

        \hline

        \multicolumn{1}{c|}{\multirow{4}{*}{\scriptsize{\makecell{Llama-2 \\ (7B)}}}} & \scriptsize{AdamW}
        & \scriptsize{391.7} & \scriptsize{10,457} & \scriptsize{188.78} & \scriptsize{51410}  \\

        & \scriptsize{8-bit AdamW}
        & \scriptsize{538.8} & \scriptsize{7,601} & \scriptsize{215.63} & \scriptsize{13053}  \\

        & \scriptsize{4-bit LPMM}
        & \scriptsize{566.4} & \scriptsize{7,231} & \scriptsize{291.26} & \scriptsize{3425.7}  \\

        \arrayrulecolor{black!50}
        \cline{2-6}
        \arrayrulecolor{black}

        & \scriptsize{4-bit~\sysname}
        & \scriptsize{446.7} & \scriptsize{9,169} & \scriptsize{273.68} & \scriptsize{3223.2}  \\

        \hline

        \multicolumn{1}{c|}{\multirow{4}{*}{\scriptsize{\makecell{ResNet18 \\ (12M)}}}} & \scriptsize{AdamW}
        & \scriptsize{18.6} & \scriptsize{3,438} & \scriptsize{0.33} & \scriptsize{89.2}  \\

        & \scriptsize{8-bit AdamW}
        & \scriptsize{22.6} & \scriptsize{2,829} & \scriptsize{0.38} & \scriptsize{22.7}  \\

        & \scriptsize{4-bit LPMM}
        & \scriptsize{30.9} & \scriptsize{2,070} & \scriptsize{0.63} & \scriptsize{35.3}  \\

        \arrayrulecolor{black!50}
        \cline{2-6}
        \arrayrulecolor{black}

        & \scriptsize{4-bit~\sysname}
        & \scriptsize{24.9} & \scriptsize{2,565} & \scriptsize{0.48} & \scriptsize{5.8}  \\
        
        \hline
        \hline
    \end{tabular}
    
    \label{table:runtime_metrics}
  \end{minipage}
  \hfill
  \begin{minipage}[t!]{0.39\textwidth}
    \centering
    \includegraphics[width=\linewidth]{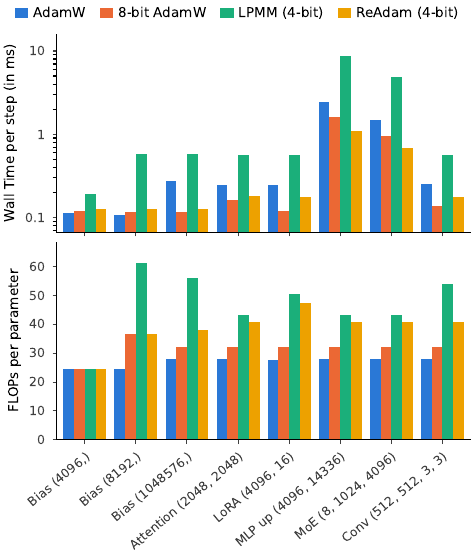}
    \captionof{figure}{\changed{Wall time and FLOPs comparison for commonly used weight shapes.}}
    \label{fig:throughput_plots}
  \end{minipage}
\end{figure}

\changed{
\paragraph{Detailed Runtime Analysis.}~\Cref{table:runtime_metrics} reports wall-clock time, Floating Point Operations~(FLOPs), and token/sample throughput for a subset of our pretraining models across~\sysname and the baselines. Overall,~\sysname achieves similar or slightly better wall-clock time and throughput than 8-bit AdamW while using $4\times$ less optimizer-state memory. Compared to LPMM,~\sysname takes significantly less time, delivers much better throughput, and achieves a $5.3\%$ relative reduction in optimizer-state memory. To check whether~\sysname is sensitive to weight shapes, in~\Cref{fig:throughput_plots}, we report wall-clock time and FLOPs across a broad set of weight shapes commonly encountered in LLMs. Consistent with~\Cref{table:runtime_metrics}, we find~\sysname to match 8-bit AdamW in wall-clock time and throughput, while outperforming LPMM across all weight shapes. Finally,~\Cref{table:theoretical_numbers} presents an analytical comparison of optimizer-state memory between~\sysname and the baselines for larger models beyond our compute budget, such as DeepSeek-V3. We observe that~\sysname's memory gains hold across all models, with the absolute magnitude of memory saved growing substantially as model scale increases.
}

\begin{wraptable}{r}{0.6\linewidth}
\caption{Impact of compression and quantization of \sysname's performance on Metamath + GSM8k and LibriSpeech 100h settings. These numbers are reported on a single seed.}
\label{table:ablation}
\centering
\resizebox{\linewidth}{!}{
\setlength{\tabcolsep}{1.42pt} 
\renewcommand{\arraystretch}{1.12}
\begin{tabular}{ l | cc | cc }
    \hline
    \hline
    
    \multicolumn{1}{c|}{\multirow{2}{*}{\textbf{\small{Method}}}} &  \multicolumn{2}{c|}{\textbf{\footnotesize{Librispeech-100h}}} & \multicolumn{2}{c}{\textbf{\footnotesize{Metamath + GSM8k}}} \\
    
    \cline{2-5}
    
    & \textbf{\scriptsize{Test Other~(WER)~$\downarrow$}} &  \textbf{\scriptsize{\makecell{Mem.}~$\downarrow$}} & \textbf{\scriptsize{Test~(Acc.)~$\downarrow$}} & \textbf{\scriptsize{\makecell{Mem.}~$\downarrow$}} \\

    \hline

    \graycell \small{Full Precision AdamW} & \graycell \small{16.2} & \graycell \small{293.5 MB} & \graycell \small{74.9} & \graycell \small{3.38 GB} \\

    \arrayrulecolor{black!30}
    \hline
    \arrayrulecolor{black}
    
    \small{Full-Precision~\sysname} & \small{16.1} & \small{293.5 MB} & \small{74.8} & \small{3.38 GB} \\
    
   \quad \small{$+$~compressing scale only} & \small{16.1} & \small{154.5 MB} & \small{74.9} & \small{1.69 GB} \\
   \quad \small{$+$~quantizing~($b=4$) update only} & \small{16.6} & \small{168.7 MB} & \small{76.4} & \small{1.90 GB} \\

      \arrayrulecolor{black!30}
    \hline
    \arrayrulecolor{black}

   \small{Fully compressed~\sysname} & \small{} & \small{} & \small{} & \small{} \\
    
   \quad \small{$-$ w/ $b=2$ bits} & \multicolumn{2}{c|}{\textcolor{red}{no convergence}} & \textbf{\small{78.0}} & \textbf{\small{112.6 MB}} \\
   \quad \small{$-$ w/ $b=3$ bits} & \small{16.9} & \textbf{\small{23.32 MB}} & \small{77.5} & \small{222.1 MB} \\
   \quad \small{$-$ w/ $b=4$ bits} & \small{16.6} & \small{23.35 MB} & \small{76.5} & \small{222.2 MB} \\
   \quad \small{$-$ w/ $b=5$ bits} & \small{16.1} & \small{41.57 MB} & \small{76.5} & \small{439.1 MB} \\
   \quad \small{$-$ w/ $b=6$ bits} & \small{16.1} & \small{41.69 MB} & \small{75.7} & \small{439.1 MB} \\
   \quad \small{$-$ w/ $b=8$ bits} & \small{16.0} & \small{42.19 MB} & \small{75.1} & \small{439.2 MB} \\
    
    \hline
    \hline
\end{tabular}
}
\end{wraptable}

\noindent \textbf{Ablations.} To understand how quantizing and compression of our new states impact performance and memory savings, in~\Cref{table:ablation}, we show two ablation experiments on LibriSpeech-100h from-scratch training and Metamath+GSM8k PEFT finetuning by (i) compressing a subset of our states and (ii) varying the number of bits used in the quantization of $\tU_t$. We observe that GSM8K performance improves at low bit-widths, which could be explained as follows. The quantization levels at low bit-widths are far apart, so the states remain at their current levels until the incoming gradient signal induces a sufficiently large change. This could produce larger-than-desired updates. For finetuning, this may not be very disruptive since training starts near a local minima with more stable gradients and scope for recovery. However, for training from scratch, its impact is more pronounced, leading to 2-bit quantization failing to converge and  3-bit quantization performing poorly. Thus, $b=4$ provides a good balance between training stability and performance across varying tasks.  Regarding memory usage, our implementation uses 2-, 4- or 8-bit compression. So, the 3-bit experiment uses 4-bit storage, while the 5-bit, 6-bit experiments use 8-bit storage.


\section{Limitations and Future Work}

There are several aspects of \sysname that could be improved upon further. First, our bucketing analysis shows that $\tU_t$'s values occupy the quantization levels non-uniformly, with a small number of levels accounting for a large fraction of the values. This motivates non-uniform encoding schemes such as Huffman coding for $\tU_t$, which exploit such distributional skewness by assigning shorter codes to frequently occurring levels, thereby reducing the average number of bits required for storing these values. However, variable-length representations introduce implementation challenges, since reading and writing individual values becomes less straightforward and can limit parallelization. Such ideas have been explored in the post-training quantization regime and could potentially be useful for~\sysname~\citep{han2015deep}. 
Another observation from our bucketing analysis is that the distribution of $\tU_t$ evolves dynamically, both across parameters and throughout training. Therefore, instead of using a fixed, predetermined quantization scheme,  one could allow the quantization levels to evolve during training, thereby maintaining a quantization map that better reflects $\tU_t$'s distribution at any given time.
This could be achieved either through periodic calibration checkpoints, where clustering is invoked, or through adaptive quantization schemes that learn the representation levels during training. However, these approaches introduce additional computation and memory overhead. Since our primary goal in this work was to develop a minimal yet effective quantization technique that maintains performance while being highly memory-efficient, we leave the exploration of such sophisticated approaches to future work.
This variation in optimization dynamics across layers and components also raises the possibility of allocating the memory budget non-uniformly across the model. In particular, components that are more sensitive to quantization error can be allocated higher bit precisions, while less sensitive components could use fewer bits. Such an allocation could provide a better trade-off between performance and memory usage. 
Finally, our core principle of reformulating an optimizer to make its state more amenable to quantization can also be applied to other popular optimizers (such as~\citep{gupta2018shampoo},\citep{jordan2024muon}), which we plan to explore as future work.

\sysname can be combined with other orthogonal compression techniques, such as GaLore~\citep{pmlr-v235-zhao24s} and Adam-mini~\citep{zhang2025adam}, to achieve further memory reductions. However, preliminary experiments in this direction~(combining GaLore and~\sysname) indicate that the maximum benefit from such integrations materialize when the auxiliary tensors, like the projection matrices from GaLore, are also efficiently quantized. More exploration in this direction is left for future work.

\subsection*{AI use statement}

In this work, we used generative AI tools for editing text, formatting tables in LaTeX, some research ideation and related work discovery. We also used AI tools to generate code, which was thoroughly verified and tested by a human author. We have carefully reviewed all AI-assisted work. We take complete responsibility for the final content of this work, including text or code produced with the aid of generative AI tools. 




\bibliography{iclr2027_conference}
\bibliographystyle{iclr2027_conference}

\newpage
\appendix

\section{Scale Normalized Reparameterization of Adam}~\label[appendix]{app:scale_derivation}

\paragraph{Definitions:} Consider $\tS_{t-1} = \sqrt{\hat \tV_{t-1}}$ as our scale. Assuming $\tS_{t-1} > 0$ for the moment, we define the scale-normalized versions of $\tG_t$, $\hat \tM_t$, and $\hat \tV_t$ as:
\begin{equation}
    \tZ_t = \frac{\tG_t}{\tS_{t-1}} \quad\quad\quad \bar{\tM_t} = \frac{\hat \tM_t}{\tS_{t-1}} \quad\quad\quad \bar{\tV_t} = \frac{\hat \tV_t}{\tS_{t-1}^2} \label{eq:readam_defs}
\end{equation}

\paragraph{Deriving recurrence for scale:} Using our scale definition, unrolling $\hat{V_t}$ for one step, and simplifying, we obtain:
\begin{align}
    \tS_t &= \sqrt{\hat \tV_t} \\
    &= \sqrt{\frac{\beta_2}{(1 - \beta_2^{t})} \cdot \tV_{t-1} + \frac{(1 - \beta_2)}{(1 - \beta_2^{t})} \cdot \tG^2_t} \quad \text{\commentc{(using~\cref{eq:adam_moments,eq:adam_moments_bias_corrected})}} \\
    &= \sqrt{\frac{\beta_2 (1 -\beta_2^{t-1})}{(1 - \beta_2^{t})} \cdot \hat \tV_{t-1} + \frac{(1 - \beta_2)}{(1 - \beta_2^{t})} \cdot \tG^2_t} \quad \text{\commentc{(using $\hat \tV_{t-1}= \tV_{t-1}/(1-\beta_2^{t-1})$)}} \\
    &= \sqrt{\frac{\beta_2 (1 -\beta_2^{t-1})}{(1 - \beta_2^{t})} \cdot \tS_{t-1}^2 + \frac{(1 - \beta_2)}{(1 - \beta_2^{t})} \cdot \tG^2_t} \quad \text{\commentc{(using $\tS_{t-1} = \sqrt{\hat \tV_{t-1}})$)}} \\
    &= \sqrt{\frac{(\beta_2 -\beta_2^{t})}{(1 - \beta_2^{t})} \cdot \tS_{t-1}^2 + \frac{(1 - \beta_2)}{(1 - \beta_2^{t})} \cdot \tG^2_t} \\
    &= \sqrt{(1 - b_t) \cdot \tS_{t-1}^2 + b_t \cdot \tG^2_t} \quad \text{where $\quad b_t = \frac{(1-\beta_2)}{(1-\beta_2^t)}$}\\
    &= \tS_{t-1} \odot \sqrt{(1 - b_t) + b_t \cdot \frac{\tG^2_t}{\tS_{t-1}^2}}\\
    &= \tS_{t-1} \odot \sqrt{(1 - b_t) + b_t \cdot \tZ^2_t} \quad \text{\commentc{(using defs in~\cref{eq:readam_defs})}}
\end{align}
where $\odot$ denotes element-wise multiplication. Therefore, $\tS_t$ can be recursively computed as:
\begin{equation}
    \tS_t = \tS_{t-1} \odot \sqrt{(1 - b_t) + b_t \cdot \tZ^2_t} \quad \text{where $\quad b_t = \frac{(1-\beta_2)}{(1-\beta_2^t)}$}\\
    \label{eq:readam_scale_recurrence}
\end{equation}

\paragraph{Deriving recurrence for effective update:} Ignoring $\epsilon$, Adam's effective update in~\cref{eq:adam_update} becomes:
\begin{equation}
    \tU_t = \frac{\bar{\tM_t}}{\sqrt{\bar{\tV_t}}} \label{eq:readam_update_def}
\end{equation}
Note that multiplying and dividing~\cref{eq:readam_update_def} by $\tS_{t-1}$ directly recovers Adam's original update equation. Now, unrolling $\bar{\tM_t}$ for one step and simplifying, we get:

\begin{align}
    \tU_t &= \frac{\bar{\tM_t}}{\sqrt{\bar{\tV_t}}} \\
    &= \frac{\frac{\beta_1}{(1-\beta_1^t)} \cdot \frac{\tM_{t-1}}{\tS_{t-1}} + \frac{(1-\beta_1)}{(1-\beta_1^t)} \cdot \frac{\tG_t}{\tS_{t-1}} }{\sqrt{\bar{\tV_t}}} \quad\quad\quad \text{\commentc{(using~\cref{eq:adam_moments,eq:adam_moments_bias_corrected})}}\\
    &= \frac{\frac{\beta_1 (1 - \beta_1^{t-1})}{(1-\beta_1^t)} \cdot \frac{\hat \tM_{t-1}}{\tS_{t-1}} + \frac{(1-\beta_1)}{(1-\beta_1^t)} \cdot \frac{\tG_t}{\tS_{t-1}} }{\sqrt{\bar{\tV_t}}} \text{\commentc{(using $\hat \tM_{t-1}= \tM_{t-1}/(1-\beta_1^{t-1})$)}}\\
    &= \frac{\frac{\beta_1 (1 - \beta_1^{t-1})}{(1-\beta_1^t)} \cdot \tU_{t-1} + \frac{(1-\beta_1)}{(1-\beta_1^t)} \cdot \tZ_{t} }{\sqrt{\bar{\tV_t}}} \quad \text{\commentc{(using defs in~\cref{eq:readam_defs,eq:readam_update_def})}} \\
    &= \frac{ (1 - a_t) \cdot \tU_{t-1} + a_t \cdot \tZ_{t} }{\sqrt{\bar{\tV_t}}} \quad \quad \text{where $\quad a_t = \frac{(1-\beta_1)}{(1-\beta_1^t)}$} \\
    &= \frac{ (1 - a_t) \cdot \tU_{t-1} + a_t \cdot \tZ_{t} }{\frac{\sqrt{\hat \tV_t}}{\tS_{t-1}}} \quad \text{\commentc{(using defs in~\cref{eq:readam_defs})}} \\
    &= \frac{ (1 - a_t) \cdot \tU_{t-1} + a_t \cdot \tZ_{t} }{\frac{\tS_{t}}{\tS_{t-1}}} \quad \text{\commentc{(using $\tS_t = \sqrt{\hat \tV_t}$)}} \\
    &= \frac{ (1 - a_t) \cdot \tU_{t-1} + a_t \cdot \tZ_{t} }{\sqrt{(1 - b_t) + b_t \cdot \tZ^2_t}} \quad \text{\commentc{(using defs in~\cref{eq:readam_scale_recurrence})}}
\end{align}

Therefore, $\tU_t$ can be recursively computed as:
\begin{equation}
    \tU_t = \frac{ (1 - a_t) \cdot \tU_{t-1} + a_t \cdot \tZ_{t} }{\sqrt{(1 - b_t) + b_t \cdot \tZ^2_t}} \quad \text{where $\quad a_t = \frac{(1-\beta_1)}{(1-\beta_1^t)}$}\\
    \label{eq:readam_update_recurrence}
\end{equation}

\paragraph{Handling division-by-zero errors:} Division-by-zero can originate in two places: when computing $\tZ_t$~(since $\tS_{t-1}$ could be zero), and in the denominator during the computation of $\tU_t$. In both cases, similar to Adam, we introduce a small constant $\eps > 0$ for numerical stability. Therefore, the final equations become:

\begin{equation}
\begin{gathered}
    \begin{aligned}
        \tU_t &= \frac{(1 - a_t) \cdot \tU_{t-1} + a_t \cdot \tZ_{t}}{\sqrt{(1 - b_t) + b_t \cdot \tZ_t^{ 2} } + \epsilon} \quad\quad
        \tS_t = \tS_{t-1} \odot \sqrt{(1 - b_t) + b_t \cdot \tZ_t^{ 2}}
    \end{aligned} \\[1.5ex]
    \text{where } \quad\;\; \tZ_t = \frac{\tG_{t}}{\tS_{t-1} + \epsilon} , \;\; a_t = \frac{(1 - \beta_1)}{(1 - \beta_1^t)} \text{and } \;\; b_t = \frac{(1- \beta_2)}{(1 - \beta_2^t)}
\end{gathered}
\end{equation}

\section{Reinterpretation of Adam's Moment Estimates}~\label[appendix]{app:adam_reinterpretation}
\noindent~In Adam, the first- and second-order moments are computed as:
\begin{equation}
    \tM_t = \beta_1 \tM_{t-1} + (1-\beta_1) \tG_t \quad\quad\quad \tV_t = \beta_2 \tV_{t-1} + (1-\beta_2) \tG_t^2
\end{equation}
Unrolling these equations with $\tM_0 = \tV_0 = 0$ yields:
\begin{equation}
    \tM_t = (1-\beta_1) \sum_{k=0}^{t-1} \beta_1^k \tG_{t-k}  \quad\quad\quad \tV_t = (1-\beta_2) \sum_{k=0}^{t-1} \beta_2^k \tG_{t-k}^2 \label{eq:unrolled_adam_moments}
\end{equation}

\subsection{Rewriting the first-order moment}
Consider $\tG_{t-k} = \tG_{t} + \delta_k$. Substituting this into~\cref{eq:unrolled_adam_moments}, we get:
\begin{align}
    \tM_t &= (1-\beta_1) \sum_{k=0}^{t-1} \beta_1^k (\tG_{t} + \delta_k) \\
    &=\tG_{t} \left( (1-\beta_1) \sum_{k=0}^{t-1} \beta_1^k \right) + (1-\beta_1) \sum_{k=0}^{t-1} \beta_1^k \delta_k \\
    &=\tG_{t} \left( (1-\beta_1) \frac{(1 - \beta_1^t)}{(1 - \beta_1)} \right) + (1-\beta_1) \sum_{k=0}^{t-1} \beta_1^k \delta_k \quad \text{\commentc{(sum of G.P. with $r = \beta_1 < 1$)}} \\
    &=(1 - \beta_1^t) \tG_{t} + (1-\beta_1) \sum_{k=1}^{t-1} \beta_1^k \delta_k \quad \text{\commentc{(since $\delta_k = 0$ when $k=0$)}} \\
    &=(1 - \beta_1^t) \tG_{t} + \bunderbrace{(1-\beta_1) \sum_{k=1}^{t-1} \beta_1^k \left(\tG_{t-k} - \tG_{t} \right)}{\tE^m_t} \label{eq:adam_first_moment_residual}
\end{align}
We can simplify $\tE^m_t$ further by computing the quantity $\tE^m_t - \beta_1 \tE^m_{t-1}$:
\begin{align}
    \tE^m_t - \beta_1 \tE^m_{t-1} &= (1-\beta_1) \sum_{k=1}^{t-1} \beta_1^k \left(\tG_{t-k} - \tG_{t} \right) - (1-\beta_1) \sum_{k=1}^{t-2} \beta_1^{k+1} \left(\tG_{t-k-1} - \tG_{t-1} \right) \\
    &= (1-\beta_1) \sum_{k=1}^{t-1} \beta_1^k \left(\tG_{t-k} - \tG_{t} \right) - (1-\beta_1) \sum_{j=2}^{t-1} \beta_1^{j} \left(\tG_{t-j} - \tG_{t-1} \right) \quad \text{\commentc{(use $j = k+1$)}} \\
    &= \beta_1 (1-\beta_1) \left(\tG_{t-1} - \tG_{t} \right) + (1-\beta_1) \sum_{k=2}^{t-1} \beta_1^{k} \left[\left(\tG_{t-k} - \tG_{t} \right) - \left(\tG_{t-k} - \tG_{t-1} \right) \right] \\
    &= \beta_1 (1-\beta_1) \left(\tG_{t-1} - \tG_{t} \right) + (1-\beta_1) \sum_{k=2}^{t-1} \beta_1^{k} \left( \tG_{t-1} - \tG_{t} \right) \\
    &= (1-\beta_1) \left(\tG_{t-1} - \tG_{t} \right)\left( \beta_1 + \sum_{k=2}^{t-1} \beta_1^{k} \right) \\
    &= (1-\beta_1) \left(\tG_{t-1} - \tG_{t} \right)\left( \sum_{k=1}^{t-1} \beta_1^{k} \right) \\
    &= (1-\beta_1) \left(\tG_{t-1} - \tG_{t} \right) \left( \frac{\beta_1 (1 - \beta_1^{t-1})}{(1 - \beta_1)} \right) \\
    &= \beta_1 (1 - \beta_1^{t-1}) \left(\tG_{t-1} - \tG_{t} \right)
\end{align}
Thus, $\tE^m_t$ can be recursively computed as:
\begin{align}
   \tE^m_t &= \beta_1 \tE^m_{t-1} + \beta_1 (1 - \beta_1^{t-1}) \left(\tG_{t-1} - \tG_{t} \right)
\end{align}
Unrolling this recursive relation with $\tE^m_{1} = 0$, we get:
\begin{align}
   \tE^m_t &= \sum_{k=1}^{t-1} \beta_1^{k-1} \cdot \beta_1 (1 - \beta_1^{t-k})   \left(\tG_{t-k} - \tG_{t-k+1} \right) \\
   &= \sum_{k=1}^{t-1}  (\beta_1^k - \beta_1^{t}) \left(\tG_{t-k} - \tG_{t-k+1} \right) \\
   &= - \sum_{k=1}^{t-1}  (\beta_1^k - \beta_1^{t}) \left(\tG_{t-k+1} - \tG_{t-k} \right)
\end{align}
Substituting this into~\cref{eq:adam_first_moment_residual}, we finally get:
\begin{align}
    \tM_t &=(1 - \beta_1^t) \tG_{t} - \sum_{k=1}^{t-1}  (\beta_1^k - \beta_1^{t}) \left(\tG_{t-k+1} - \tG_{t-k} \right)
\end{align}
Consequently, the bias-corrected version looks like:
\begin{align}
    \hat \tM_t &= \frac{\tM_t}{(1 - \beta_1^t)} \\
    &= \tG_{t} - \sum_{k=1}^{t-1}  \frac{(\beta_1^k - \beta_1^{t})}{(1 - \beta_1^t)} \left(\tG_{t-k+1} - \tG_{t-k} \right) \\
    &= \tG_{t} - \sum_{k=1}^{t-1} \omega_{k,t}(\beta_1) \left(\tG_{t-k+1} - \tG_{t-k} \right)
\end{align}
where $\omega_{k,t}(\beta_1) = \frac{(\beta_1^k - \beta_1^{t})}{(1 - \beta_1^t)}$. Since $\beta_1 < 1$, for a fixed $t$, the weighting coefficient $\omega_{k,t}(\beta_1) > 0$ and it decreases monotonically with $k$, thereby giving maximum weight to the most recent gradient changes.

\subsection{Rewriting the second-order moment}
Similarly, consider $\tG_{t-k}^{ 2} = \tG_{t}^{ 2} + \rho_k$. Substituting this into~\cref{eq:unrolled_adam_moments}, we get:
\begin{align}
    \tV_t &= (1-\beta_2) \sum_{k=0}^{t-1} \beta_2^k \left(\tG_{t}^{ 2} + \rho_k \right) \\
    &=\tG_{t}^{ 2} \left( (1-\beta_2) \sum_{k=0}^{t-1} \beta_2^k \right) + (1-\beta_2) \sum_{k=0}^{t-1} \beta_2^k \rho_k \\
    &=\tG_{t}^{ 2} \left( (1-\beta_2) \frac{(1 - \beta_2^t)}{(1 - \beta_2)} \right) + (1-\beta_2) \sum_{k=0}^{t-1} \beta_2^k \rho_k \quad \text{\commentc{(sum of G.P. with $r = \beta_2 < 1$)}} \\
    &=(1 - \beta_2^t) \tG_{t}^{ 2} + (1-\beta_2) \sum_{k=1}^{t-1} \beta_2^k \rho_k \quad \text{\commentc{(since $\rho_k = 0$ when $k=0$)}} \\
    &=(1 - \beta_2^t) \tG_{t}^{ 2} + \bunderbrace{(1-\beta_2) \sum_{k=1}^{t-1} \beta_2^k \left(\tG_{t-k}^{ 2} -\tG_{t}^{ 2}\right)}{\tE^v_t} \label{eq:adam_second_moment_residual}
\end{align}
Just like before, we can simplify $\tE^v_t$ further by computing the quantity $\tE^v_t - \beta_2 \tE^v_{t-1}$:
\begin{align}
    \tE^v_t - \beta_2 \tE^v_{t-1} &= (1-\beta_2) \sum_{k=1}^{t-1} \beta_2^k \left( \tG_{t-k}^{ 2} - \tG_{t}^{ 2}\right) - (1-\beta_2) \sum_{k=1}^{t-2} \beta_2^{k+1} \left(\tG_{t-k-1}^{ 2} - \tG_{t-1}^{ 2} \right) \\
    &= (1-\beta_2) \sum_{k=1}^{t-1} \beta_2^k \left( \tG_{t-k}^{ 2} - \tG_{t}^{ 2} \right) - (1-\beta_2) \sum_{j=2}^{t-1} \beta_2^{j} \left(\tG_{t-j}^{ 2} - \tG_{t-1}^{ 2} \right) \notag\\ 
    &\hspace{8.5cm}~\text{\commentc{(use $j = k+1$)}} \\
    &= \beta_2 (1-\beta_2) \left( \tG_{t-1}^{ 2} - \tG_{t}^{ 2} \right) +  \notag\\
    &\hspace{3cm}~(1-\beta_2) \sum_{k=2}^{t-1} \beta_2^{k} \left[ \left( \tG_{t-k}^{ 2} - \tG_{t}^{ 2} \right) - \left( \tG_{t-k}^{ 2} - \tG_{t-1}^{ 2} \right) \right] \\
    &= \beta_2 (1-\beta_2) \left( \tG_{t-1}^{ 2} - \tG_{t}^{ 2} \right) + (1-\beta_2) \sum_{k=2}^{t-1} \beta_2^{k} \left( \tG_{t-1}^{ 2} - \tG_{t}^{ 2} \right) \\
    &= (1-\beta_2) \left( \tG_{t-1}^{ 2} - \tG_{t}^{ 2} \right)  \left( \beta_2 + \sum_{k=2}^{t-1} \beta_2^{k} \right) \\
    &= (1-\beta_2) \left( \tG_{t-1}^{ 2} - \tG_{t}^{ 2} \right)  \left( \sum_{k=1}^{t-1} \beta_2^{k} \right) \\
    &= (1-\beta_2) \left( \tG_{t-1}^{ 2} - \tG_{t}^{ 2} \right)  \left( \frac{\beta_2 (1 - \beta_2^{t-1})}{(1 - \beta_2)} \right) \\
    &= \beta_2 (1 - \beta_2^{t-1}) \left( \tG_{t-1}^{ 2} - \tG_{t}^{ 2} \right) 
\end{align}
This yields the recursive formulation for $\tE^v_t$:
\begin{align}
   \tE^v_t &= \beta_2 \tE^v_{t-1} + \beta_2 (1 - \beta_2^{t-1}) \left( \tG_{t-1}^{ 2} - \tG_{t}^{ 2} \right) 
\end{align}
Unrolling this recursive relation with $\tE^v_{1} = 0$, we get:
\begin{align}
   \tE^v_t &= \sum_{k=1}^{t-1} \beta_2^{k-1} \cdot \beta_2 (1 - \beta_2^{t-k})   \left( \tG_{t-k}^{ 2} - \tG_{t-k+1}^{ 2} \right) \\
   &= \sum_{k=1}^{t-1}  (\beta_2^k - \beta_2^{t}) \left(\tG_{t-k}^{ 2} - \tG_{t-k+1}^{ 2} \right) \\
   &= - \sum_{k=1}^{t-1}  (\beta_2^k - \beta_2^{t}) \left( \tG_{t-k+1}^{ 2} - \tG_{t-k}^{ 2} \right)
\end{align}
Substituting this into~\cref{eq:adam_second_moment_residual}, we get:
\begin{align}
    \tV_t &=(1 - \beta_2^t) \tG_{t}^{ 2} - \sum_{k=1}^{t-1}  (\beta_2^k - \beta_2^{t}) \left( \tG_{t-k+1}^{ 2} - \tG_{t-k}^{ 2} \right)
\end{align}
Finally, the bias-corrected version looks like:
\begin{align}
    \hat \tV_t &= \frac{\tV_t}{(1 - \beta_2^t)} \\
    &= \tG_{t}^2 - \sum_{k=1}^{t-1}  \frac{(\beta_2^k - \beta_2^{t})}{(1 - \beta_2^t)} \left(\tG_{t-k+1}^2 - \tG_{t-k}^2 \right) \\
    &= \tG_{t}^{ 2} - \sum_{k=1}^{t-1} \omega_{k,t}(\beta_2) \left( \tG_{t-k+1}^{ 2} - \tG_{t-k}^{ 2} \right)
\end{align}
where $\omega_{k,t}(\beta_2) = \frac{(\beta_2^k - \beta_2^{t})}{(1 - \beta_2^t)}$. Since $\beta_2 < 1$, for a fixed $t$, $\omega_{k,t}(\beta_2) > 0$ and decreases monotonically with $k$, assigning maximum weight to the most recent changes in squared-gradient values.

\subsection{Deriving the normalized second-moment drift}

Recall the following definitions of $\hat \tV_t$, the squared gradient drift $\tD^v_t$, and its normalized counterpart $\td^v_t$:
\begin{equation}
    \hat \tV_t = \tS_t^2, \quad\quad \tD^v_t = \tG_t^2 - \hat \tV_t, \quad\quad \td^v_t = \frac{\tD^v_t}{\tS_t^2} \label{eq:defns}
\end{equation}

From the definition of $\tV_t$ and $\hat \tV_t = \frac{\tV_t}{1 - \beta_2^t}$, we can write:
\begin{equation}
    \hat \tV_t = \frac{\beta_2 - \beta_2^t}{1 - \beta_2^t} \hat \tV_{t-1} + \frac{1-\beta_2}{1 - \beta_2^t} \tG_t^2 \nonumber
\end{equation}

Substituting $\hat \tV_t = \tS_t^2$, $\hat \tV_{t-1} = \tS_{t-1}^2$, and rearranging terms gives us:
\begin{equation}
(1 - \beta_2)(\tG_t^2 - \tS_t^2) = (\beta_2 - \beta_2^t)(\tS_t^2 - \tS_{t-1}^2)     \nonumber
\end{equation}

Given $\tD^v_t = \tG_t^2 - \hat \tV_t  = \tG_t^2 - \hat \tS^2_t$, we can write:
\begin{equation}
\tD_t^v = \frac{\beta_2 - \beta_2^t}{1 - \beta_2}(\tS_t^2 - \tS_{t-1}^2)     \label{eq:drift2}
\end{equation}

Thus, from the definition of $\td^v_t$ in \Cref{eq:defns} and  \Cref{eq:drift2}, $\td^v_t$ can be further expanded and written as:
\begin{align}
    \td^v_t &= \frac{\beta_2 - \beta_2^t}{1 - \beta_2}\frac{(\tS_t^2 - \tS_{t-1}^2)}{\tS_t^2} \\ \nonumber
    &= \frac{\beta_2 - \beta_2^t}{1 - \beta_2}\left[ 1-\left(\frac{\tS_{t-1}}{\tS_t}\right)^2 \right] \nonumber
\end{align}

\subsection{Detailed results on Commonsense Reasoning Task}

\begin{table*}[h]
\centering
\caption{Performance comparison between~\sysname, full-precision AdamW~(fp32)~\citep{adamw}, 8-bit AdamW~\citep{8bitadam}, and various LPMM configurations~\citep{4bitadam} on Commonsense Reasoning Task using DoRA with rank $r=32$ on Llama3. DTQ and AF stand for Dynamic Tree Quantization and Adafactor, respectively.}
\label{table:commonsense}
\begingroup
\setlength{\tabcolsep}{4pt} 
\renewcommand{\arraystretch}{1.3}
\begin{tabular*}{0.85\linewidth}{l|cccc}
\hline
\hline
\multicolumn{1}{c|}{\textbf{\small{Method}}}
& \textbf{\small{Arc-E~(Acc.)}~$\uparrow$}
& \textbf{\small{Arc-C~(Acc.)}~$\uparrow$}
& \textbf{\small{OBQA~(Acc.)}~$\uparrow$}
& \textbf{\small{SIQA~(Acc.)}~$\uparrow$} \\

\arrayrulecolor{black!50}
\cline{1-5}
\arrayrulecolor{black}

\small{AdamW}
& \normalsize{\readamscore{92.96}{0.87}} & \readamscore{82.71}{0.65}
& \readamscore{87.67}{1.07} & \readamscore{81.47}{0.72} \\

\small{8-bit AdamW}
& \readamscore{92.61}{0.31} & \readamscore{83.16}{0.91}
& \readamscore{87.67}{1.33} & \yellowcell \readambest{82.14}{0.66} \\

\small{4-bit LPMM~(DTQ)}
& \readamscore{91.25}{1.72} & \readamscore{81.17}{0.80}
& \readamscore{87.80}{0.60} & \readamscore{80.59}{0.37} \\

\small{4-bit LPMM~(AF)}
& \readamscore{91.98}{0.32} & \readamscore{81.80}{1.08}
& \readamscore{87.93}{0.53} & \readamscore{81.32}{1.02} \\

\small{5-bit LPMM~(DTQ)}
& \readamscore{92.58}{0.58} & \readamscore{82.42}{0.85}
& \readamscore{88.07}{2.07} & \readamscore{80.91}{0.98} \\

\small{5-bit LPMM~(AF)}
& \readamscore{92.69}{0.20} & \readamscore{83.13}{0.91}
& \readamscore{88.60}{1.00} & \readamscore{81.22}{0.15} \\

\arrayrulecolor{black!30}
    \hline
\arrayrulecolor{black}

\small{4-bit \sysname~(ours)}
& \yellowcell \readambest{93.53}{0.56} & \yellowcell \readambest{84.13}{0.43}
& \readamscore{88.67}{0.33} & \readamscore{81.46}{0.45} \\

\small{5-bit \sysname~(ours)}
& \readamscore{93.08}{0.53} & \readamscore{83.08}{0.40}
& \yellowcell \readambest{88.80}{2.00} & \readamscore{81.63}{0.61} \\

\hline
\hline
\end{tabular*}
\endgroup
\end{table*}

\subsection{Analytical Optimizer State Memory Analysis}
To understand the memory requirements of~\sysname and the baselines when training even larger models, we simulate the amount of GPU memory required to maintain the optimizer states when training these models by closely following the mechanisms employed in the original implementation with their default hyperparameters. As seen in~\Cref{table:theoretical_numbers}, the memory saved using \sysname compared to LPMM becomes more substantial with larger model sizes. We note these numbers are only indicative; training such large models (which is beyond our available compute budget) requires sophisticated pipelines that may result in the empirical gains being slightly different.

\begin{table*}[h]
\centering
\caption{Comparison of optimizer memory requirements between~\sysname and the baseline optimizers for models spanning from 1B to 680B parameters.\colorbox{blue!20}{$\phantom{x}$} highlights the method with the maximum memory savings. The numbers reported here are analytical estimates computed using each model's parameter metadata and closely following the mechanisms and default hyperparameters of each optimizer.}
\label{table:theoretical_numbers}
\centering
\resizebox{\linewidth}{!}{
\setlength{\tabcolsep}{1.42pt} 
\renewcommand{\arraystretch}{1.12}
\begin{tabular}{ l | c| cc | cc | c | c }
    \hline
    \hline

    \multicolumn{1}{c|}{\multirow{2}{*}{\textbf{\small{Model}}}} & \multirow{2}{*}{\textbf{\small{Params}}} & \multicolumn{2}{c|}{\textbf{\small{AdamW}}} & \multicolumn{2}{c|}{\textbf{\small{LPMM~(4 bit)}}} & \textbf{\small{\sysname}} & \multirow{2}{*}{\textbf{\small{Memory Saved}}} \\

    \cline{3-6}

    & & \textbf{\small{full precision}} & \textbf{\small{8 bit}} & \textbf{\small{w/ DTQ}} & \textbf{\small{w/ Adafactor}} & \textbf{\small{4 bit}} \\

    \hline

   \multicolumn{8}{l}{\textbf{\small{Llama family of models}}} \\

    \quad $-$\small{Llama-3.2-1B} & \readammem{1.24}{B} & \readammem{9.21}{GB} & \readammem{2.31}{GB} & \readammem{1.22}{GB} & \readammem{0.62}{GB} & \bluecell \readammem{0.58}{GB} &  \graycell \readammemsaved{0.04}{GB}{6.45} \\

    \quad $-$\small{Llama-3.1-8B} & \readammem{8.03}{B} & \readammem{59.83}{GB} & \readammem{14.99}{GB} & \readammem{7.95}{GB} & \readammem{3.98}{GB} & \bluecell \readammem{3.75}{GB} &  \graycell \readammemsaved{0.23}{GB}{5.78} \\

    \quad $-$\small{Llama-3-70B} & \readammem{70.55}{B} & \readammem{525.7}{GB} & \readammem{131.7}{GB} & \readammem{69.82}{GB} & \readammem{34.96}{GB} & \bluecell \readammem{32.91}{GB} &  \graycell \readammemsaved{2.05}{GB}{5.86} \\
    
    \quad $-$\small{Llama-3.1-405B-Instruct} & \readammem{405.8}{B} & \readammem{3023.8}{GB} & \readammem{757.4}{GB} & \readammem{401.6}{GB} & \readammem{200.9}{GB} & \bluecell \readammem{189.1}{GB} &  \graycell \readammemsaved{11.8}{GB}{5.87} \\

    \arrayrulecolor{black!50}
    \hline
    \arrayrulecolor{black}

   \multicolumn{8}{l}{\textbf{\small{Gemma family of models}}} \\
   
    \quad $-$\small{Gemma-4-E4B} & \readammem{8.00}{B} & \readammem{59.58}{GB} & \readammem{14.93}{GB} & \readammem{7.92}{GB} & \readammem{3.98}{GB} & \bluecell \readammem{3.74}{GB} &  \graycell \readammemsaved{0.24}{GB}{6.03} \\
    
    \quad $-$\small{Gemma-4-31B} & \readammem{31.27}{B} & \readammem{233.0}{GB} & \readammem{58.37}{GB} & \readammem{30.95}{GB} & \readammem{15.51}{GB} & \bluecell \readammem{14.60}{GB} &  \graycell \readammemsaved{0.91}{GB}{5.87} \\

    \arrayrulecolor{black!50}
    \hline
    \arrayrulecolor{black}

   \multicolumn{8}{l}{\textbf{\small{Miscelleneous models}}} \\
    
    \quad $-$\small{Qwen2.5-72B-Instruct} & \readammem{72.71}{B} & \readammem{541.7}{GB} & \readammem{135.7}{GB} & \readammem{71.95}{GB} & \readammem{36.02}{GB} & \bluecell \readammem{33.92}{GB} &  \graycell \readammemsaved{2.10}{GB}{5.83} \\
    
    \quad $-$\small{C4ai-command-r-plus} & \readammem{103.8}{B} & \readammem{773.4}{GB} & \readammem{193.7}{GB} & \readammem{102.7}{GB} & \readammem{51.41}{GB} & \bluecell \readammem{48.40}{GB} &  \graycell \readammemsaved{3.01}{GB}{5.85} \\
    
    \quad $-$\small{Snowflake-arctic-instruct} & \readammem{478.6}{B} & \readammem{3565.7}{GB} & \readammem{893.2}{GB} & \readammem{473.6}{GB} & \readammem{237.4}{GB} & \bluecell \readammem{223.5}{GB} &  \graycell \readammemsaved{13.92}{GB}{5.86} \\
    
    \quad $-$\small{DeepSeek-V3} & \readammem{684.5}{B} & \readammem{5100.2}{GB} & \readammem{1277.8}{GB} & \readammem{677.6}{GB} & \readammem{340.6}{GB} & \bluecell \readammem{320.6}{GB} & \graycell \readammemsaved{19.92}{GB}{5.85} \\
    
    \hline
    \hline
\end{tabular}
}
\end{table*}

\subsection{Detailed results on Language Model Evaluation Harness benchmark}

\begin{table*}[h]
\centering
\caption{Accuracy comparison between~\sysname, full-precision AdamW~(fp32)~\citep{adamw}, 8-bit AdamW~\citep{8bitadam}, and 4-bit LPMM~\citep{4bitadam} on a subset of evaluation tasks from the Language Model Evaluation Harness framework~\citep{eval-harness}. The evaluation tasks include: Commonsense~(HellaSwag, PIQA), Science~(ARC-Easy, SciQ), Knowledge~(MMLU), Reading comprehension~(RACE), and Truthfulness~(TruthfulQA).}
\label{table:lm_eval}
\begingroup
\setlength{\tabcolsep}{4pt} 
\begin{tabular*}{0.915\linewidth}{l|c|cc|cc|c|c|c|c}
\hline
\hline
\multicolumn{1}{c|}{\multirow{1}{*}{\textbf{\scriptsize{Model}}}}
& \multirow{1}{*}{\textbf{\scriptsize{Optimizer}}}
& \textbf{\scriptsize{HellaSwag}}
& \textbf{\scriptsize{PIQA}}
& \textbf{\scriptsize{ARC-Easy}}
& \textbf{\scriptsize{SciQ}}
& \textbf{\scriptsize{MMLU}} 
& \textbf{\scriptsize{RACE}}
& \textbf{\scriptsize{TruthfulQA}} & \textbf{\scriptsize{Average}} \\


\arrayrulecolor{black!50}
\cline{1-10}
\arrayrulecolor{black}

\multirow{4}{*}{\scriptsize{GPT2-770M}} & \scriptsize{AdamW}
& \scriptsize{31.7} & \scriptsize{65.1} & \scriptsize{49.5} & \scriptsize{79.5} & \scriptsize{25.7} & \scriptsize{40.7} & \scriptsize{29.4} & \graycell \scriptsize{45.9}  \\

& \scriptsize{8-bit AdamW} & \scriptsize{32.1} & \scriptsize{66.4} & \scriptsize{49.8} & \scriptsize{76.9} & \scriptsize{25.7} & \scriptsize{41.1} & \scriptsize{30.0} & \graycell \scriptsize{46.0} \\
& \scriptsize{4-bit LPMM} & \scriptsize{31.7} & \scriptsize{65.1} & \scriptsize{49.0} & \scriptsize{77.3} & \scriptsize{25.7} & \scriptsize{41.7} & \scriptsize{29.4} & \graycell \scriptsize{45.7} \\

\arrayrulecolor{black!50}
\cline{2-10}
\arrayrulecolor{black}

& \scriptsize{4-bit \sysname} & \scriptsize{31.3} & \scriptsize{65.2} & \scriptsize{48.6} & \scriptsize{77.7} & \scriptsize{26.9} & \scriptsize{42.6} & \scriptsize{28.2} & \graycell \scriptsize{45.8} \\

\arrayrulecolor{black!30}
    \hline
\arrayrulecolor{black}

\multirow{4}{*}{\scriptsize{Llama2-271M}} & \scriptsize{AdamW}
& \scriptsize{30.5} & \scriptsize{65.8} & \scriptsize{44.2} & \scriptsize{74.5} & \scriptsize{25.8} & \scriptsize{41.6} & \scriptsize{27.6} & \graycell \scriptsize{44.3}  \\

& \scriptsize{8-bit AdamW} & \scriptsize{30.4} & \scriptsize{65.6} & \scriptsize{44.0} & \scriptsize{74.0} & \scriptsize{24.0} & \scriptsize{42.9} & \scriptsize{28.7} & \graycell \scriptsize{44.2}  \\
& \scriptsize{4-bit LPMM} & \scriptsize{30.3} & \scriptsize{66.3} & \scriptsize{42.4} & \scriptsize{71.9} & \scriptsize{24.4} & \scriptsize{41.4} & \scriptsize{27.2} & \graycell \scriptsize{43.4}  \\

\arrayrulecolor{black!50}
\cline{2-10}
\arrayrulecolor{black}

& \scriptsize{4-bit \sysname} & \scriptsize{30.0} & \scriptsize{65.2} & \scriptsize{42.2} & \scriptsize{72.3} & \scriptsize{24.2} & \scriptsize{40.8} & \scriptsize{28.7} & \graycell \scriptsize{43.3} \\

\arrayrulecolor{black!30}
    \hline
\arrayrulecolor{black}

\multirow{4}{*}{\scriptsize{Llama3-490M}} & \scriptsize{AdamW}
& \scriptsize{31.2} & \scriptsize{67.6} & \scriptsize{46.6} & \scriptsize{72.8} & \scriptsize{24.7} & \scriptsize{41.5} & \scriptsize{29.2} & \graycell \scriptsize{44.8} \\

& \scriptsize{8-bit AdamW} & \scriptsize{31.3} & \scriptsize{67.4} & \scriptsize{47.3} & \scriptsize{73.0} & \scriptsize{24.7} & \scriptsize{44.2} & \scriptsize{27.4} & \graycell \scriptsize{45.0} \\
& \scriptsize{4-bit LPMM} & \scriptsize{30.8} & \scriptsize{67.3} & \scriptsize{44.9} & \scriptsize{71.1} & \scriptsize{23.8} & \scriptsize{40.2} & \scriptsize{28.9} & \graycell \scriptsize{43.8} \\

\arrayrulecolor{black!50}
\cline{2-10}
\arrayrulecolor{black}

& \scriptsize{4-bit \sysname} & \scriptsize{30.4} & \scriptsize{67.0} & \scriptsize{45.8} & \scriptsize{69.2} & \scriptsize{24.9} & \scriptsize{41.8} & \scriptsize{27.0} & \graycell \scriptsize{43.7} \\






\hline
\hline
\end{tabular*}
\endgroup
\end{table*}

\end{document}